\documentclass[letterpaper,10pt,conference]{ieeeconf}

\IEEEoverridecommandlockouts
\usepackage{microtype}
\usepackage{amsmath,amssymb,bm}
\usepackage{cite}
\usepackage{balance}
\usepackage{graphicx}
\usepackage{placeins}

\usepackage{subcaption}
\usepackage[hidelinks]{hyperref}

\title{\LARGE \bf
Dexterous In-Hand Reorientation via Proprioceptive World Action Model
}

\hypersetup{
  pdftitle={Dexterous In-Hand Reorientation via Proprioceptive World Action Model},
  pdfauthor={Zitong Feng, Jiayi Chen, Jiangran Lyu, Li Yi, He Wang}
}
\author{Zitong Feng$^{1}$, Jiayi Chen$^{1}$, Jiangran Lyu$^{1}$, Li Yi$^{2,\dagger}$, and He Wang$^{1,\dagger}$%
\thanks{$^{1}$Peking University, Beijing, China.\quad $^{2}$Tsinghua University, Beijing, China.}%
\thanks{$^{\dagger}$Corresponding authors: Li Yi and He Wang.}%
\thanks{This work has been submitted to the IEEE for possible publication. Copyright may be transferred without notice, after which this version may no longer be accessible.}%
}

\begin{document}

\makeatletter
\IEEEaftertitletext{%
  \vspace{0.5em}%
  \begin{minipage}{\textwidth}
    \centering
    \includegraphics[width=\textwidth,keepaspectratio]{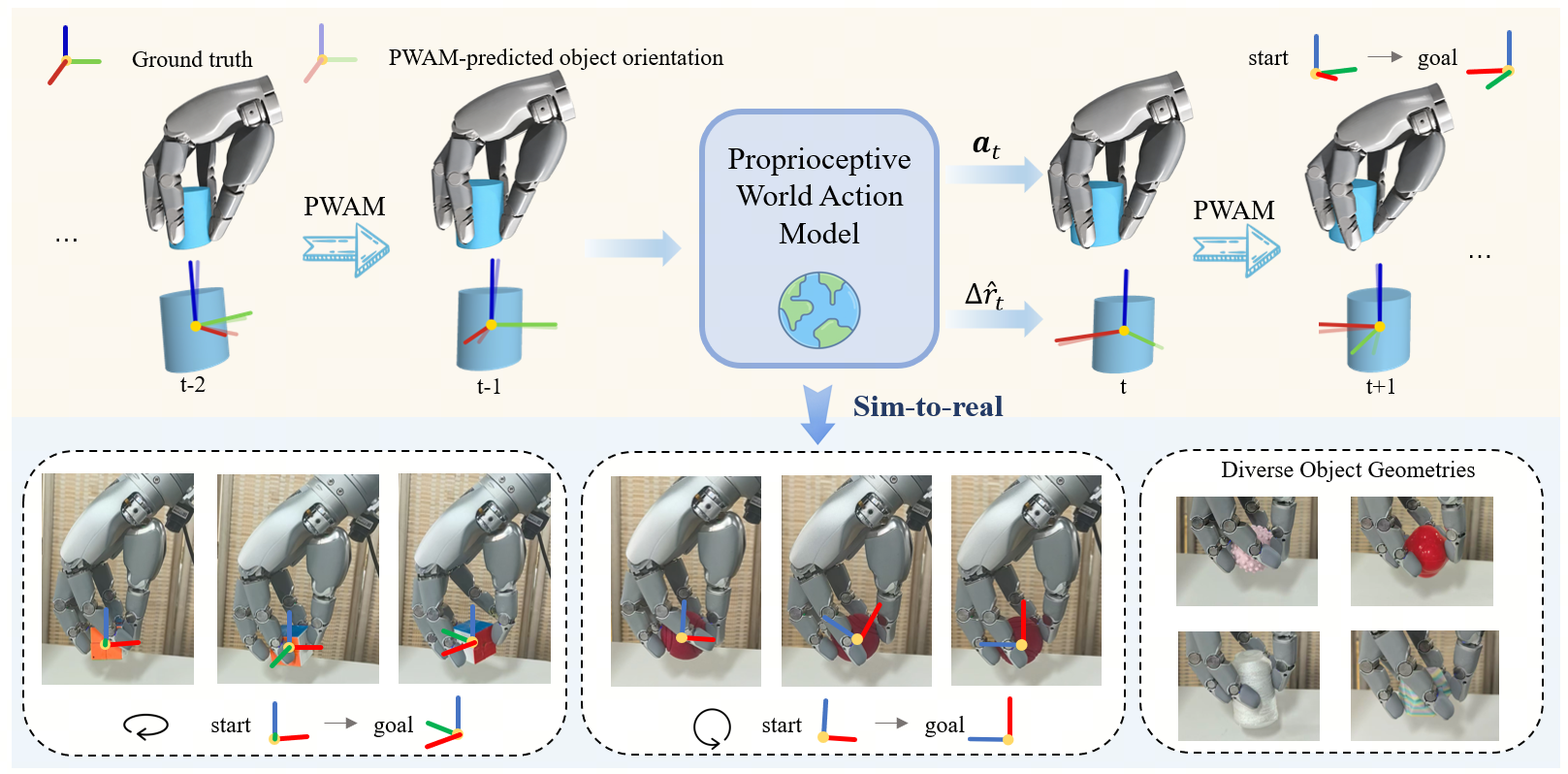}%
    \refstepcounter{figure}%
    \@makecaption{Fig.~\thefigure}{\textbf{Overview of Proprioceptive World Action Model for Goal-Conditioned In-Hand Reorientation. }
    \textbf{Top:} Given the desired object pose goal, our Proprioceptive World Action Model (PWAM) simultaneously predicts manipulation actions and estimates the resulting object orientation, leveraging only historical proprioceptive information without external visual or tactile sensors.
    \textbf{Down:} After being trained in simulation, the learned policy transfers to a real 22-DoF, five-finger Sharpa hand, enabling multi-axis reorientation and generalizing across diverse object geometries. Note that these highly symmetric objects under extreme hand occlusion are hard to track with external visual pose trackers.}
  \end{minipage}%
  \vspace{0.5em}%
}
\makeatother

\maketitle
\thispagestyle{empty}
\pagestyle{empty}

\begin{abstract}

Dexterous in-hand reorientation requires coordinated manipulation under complex hand-object interactions and accurate estimation of object orientation. Reorientation about different commanded rotation axes further increases the complexity of dexterous manipulation. Meanwhile, obtaining reliable object poses remains challenging in real-world scenarios. Vision-based pose estimation approaches are vulnerable to variations in illumination, object occlusions, and ambiguities caused by highly symmetric objects, limiting their robustness for dexterous manipulation. To address these challenges, we propose a Proprioceptive World Action Model (PWAM), which learns the interaction dynamics between robot actions and object motions and estimates object orientation from proprioceptive observations without external visual or tactile sensing. By coupling action generation with predictive modeling of object rotation and hand-joint motion, PWAM enables closed-loop reorientation using only proprioceptive information, allowing challenging palm-down reorientation to be learned with a relatively simple training framework. Furthermore, a single goal-conditioned policy performs reorientation about all three commanded rotation axes ($x$, $y$, and $z$), without requiring axis-specific policies or additional hierarchical control structures. Experiments on a 22-DoF, five-finger Sharpa hand demonstrate effective reorientation across diverse objects and commanded rotation axes in both simulation and real-world settings. The proposed approach demonstrates adaptation to unseen objects and varying interaction conditions, highlighting the potential of predictive world modeling for proprioceptive dexterous manipulation.

\end{abstract}

\section{Introduction}

\label{sec:introduction}

Dexterous manipulation enables robots to reposition objects through coordinated finger motions and changing contact configurations. In-hand reorientation is particularly challenging because the desired object motion emerges from complex hand--object interactions rather than a predefined kinematic trajectory. Recent advances in deep reinforcement learning (RL) have enabled dexterous hands to learn such contact-rich manipulation skills\cite{openai2018dactyl,qi2023rotateit}. However, robust reorientation remains difficult when the object state and interaction dynamics are unavailable at deployment.

Vision and tactile sensing provide natural ways to obtain these missing interaction states. Visual methods can estimate object pose and motion during manipulation, while tactile sensing provides information about contact locations and interaction forces\cite{qi2023rotateit,yin2023rotating,yang2024anyrotate,yang2023tacgnn}. However, both sensing modalities have practical limitations for dexterous in-hand manipulation. Vision can become unreliable under severe hand occlusion, unfavorable illumination, or highly symmetric objects with ambiguous orientation cues, while tactile sensing requires additional hardware and introduces sensing, calibration, and sim-to-real challenges. These limitations motivate an alternative approach that extracts task-relevant information from the robot's own proprioceptive sensing, without relying on external visual or tactile observations.

World action models provide a promising way to obtain such information by learning how the robot's actions affect the evolution of the surrounding world. In addition to generating manipulation actions, the model predicts the resulting state changes, thereby capturing the interaction dynamics between the robot and its environment. This formulation has been explored in a variety of embodied and model-based learning settings, where action-conditioned prediction provides useful representations for control. We argue that this predictive perspective is particularly suitable for in-hand reorientation: although the object's absolute pose is not directly observable from proprioception, the temporal evolution of hand joints and their interaction with the object contain implicit information about how the object rotates. Modeling these changes therefore offers a natural way to predict object rotation from proprioceptive interaction and provide task-relevant information for reorientation.

Based on this observation, we introduce a Proprioceptive World Action Model (PWAM) for vision- and tactile-free in-hand reorientation. PWAM jointly generates the manipulation action and predicts the next-step object rotation increment and hand-joint motion from a shared representation. During deployment, the predicted rotation increments are recursively accumulated to estimate the object's orientation, providing an estimate of the evolving object state without requiring direct pose observations.

We further build a two-stage privileged learning framework around these predictive representations. In Stage~1, the PWAM is trained with privileged object properties and contact information while jointly learning hand--object motion dynamics. In Stage~2, PWAM is frozen, and ProprioAdapt modules reconstruct the privileged object properties and contact information from a temporal history of proprioceptive observations augmented with PWAM predictions.

We evaluate the proposed framework on a 22-DoF, five-finger Sharpa hand in simulation across multiple object geometries and rotations about the $x$-, $y$-, and $z$-axes. The framework achieves reliable in-hand reorientation by leveraging PWAM-predicted object orientation, while maintaining consistent performance across unseen object geometries. We further conduct ablation studies on PWAM components and privileged contact information to analyze their individual contributions. Finally, real-robot experiments demonstrate in-hand reorientation on the Sharpa hand without external visual or tactile sensing, and experiments on a LEAP Hand further evaluate the framework across different dexterous hand platforms.

The main contributions of this work are summarized as follows:

\begin{itemize}

\item We introduce a Proprioceptive World Action Model (PWAM) that jointly generates manipulation actions and predicts object rotation increments and hand-joint motion from proprioceptive observations.

\item We develop a PWAM-guided proprioceptive adaptation framework to infer object-property and contact latents from temporal history without privileged information.

\item We demonstrate goal-conditioned multi-axis in-hand reorientation across training and unseen object geometries and validate deployment on a real 22-DoF Sharpa hand.

\end{itemize}

\begin{figure*}[t]
\centering
\makebox[\textwidth][c]{%
  \includegraphics[width=\textwidth,keepaspectratio]{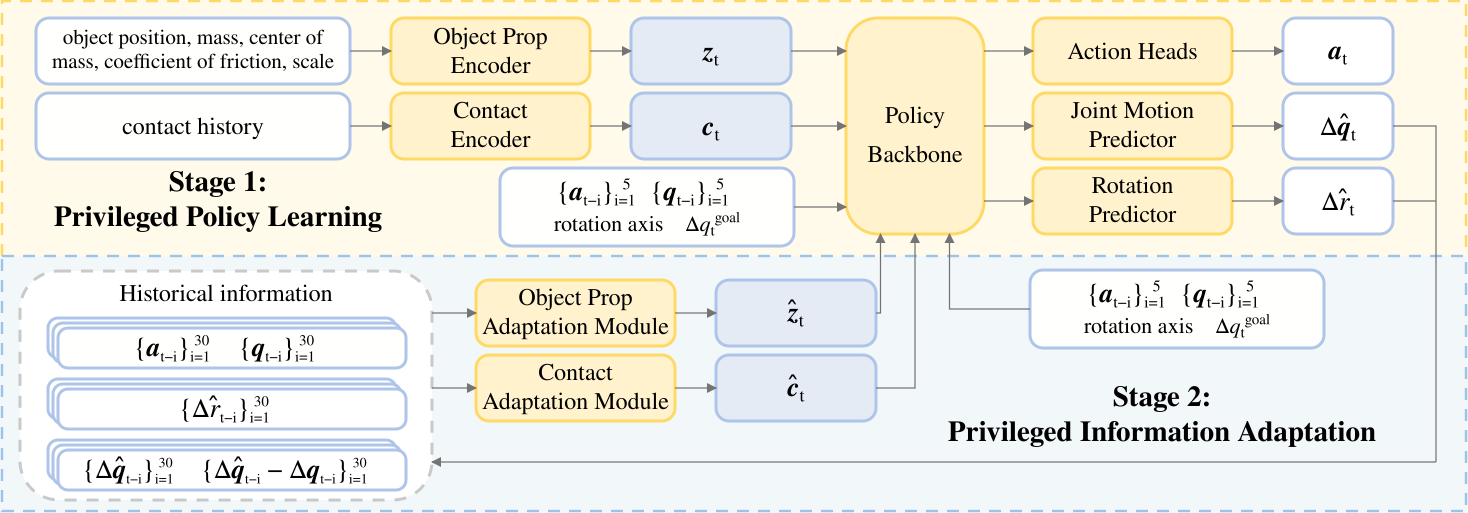}%
}
\caption{\textbf{Two-Stage Policy Learning and Adaptation.}
Stage~1 trains a Proprioceptive World Action Model (PWAM) that, conditioned on object properties and contact history, jointly generates manipulation actions and predicts an object rotation increment and hand-joint motion. Stage~2 freezes the Stage-1 PWAM and uses proprioceptive history together with PWAM predictions to infer task-relevant latent states, which are then fed back to the PWAM to perform goal-conditioned in-hand reorientation without privileged information at deployment. }
\label{fig:overview}
\end{figure*}

\section{Related Work}

\noindent\textbf{Learning-Based Dexterous Manipulation and Reorientation.}
Classical dexterous in-hand manipulation has been extensively studied through contact modeling, planning, finger gaiting, compliance, and force control~\cite{fearing1986force,han1998dextrous,rus1999inhand,saut2007dexterous,mordatch2012contact,bai2014palm,teeple2022friction,morgan2022complex,patidar2023cube,sieler2023soft,bhatt2022robust}. More recently, learning-based dexterous manipulation has advanced rapidly through reinforcement learning and imitation, enabled by large-scale simulation and improved policy optimization~\cite{openai2018dactyl,qi2023hora,yin2023rotating,khandate2023sampling,khandate2023subskill,gupta2021resetfree,schulman2017ppo,makoviychuk2021isaacgym}. In parallel, multimodal sensing and improved hand--object perception have expanded dexterous manipulation to more diverse objects, tasks, and deployment settings~\cite{qi2023rotateit,yang2024anyrotate,yang2023tacgnn,chen2024objectcentric,yuan2024synesthesia,qin2023dexpoint,wen2023bundlesdf,suresh2023neuralfeels,chen2023sequential,lin2024twisting,huang2023handover}. Recent work has further extended in-hand rotation to goal-conditioned reorientation. DeXtreme improved the robustness and agility of sim-to-real reorientation through GPU-accelerated training and automatic domain randomization~\cite{handa2022dextreme}, while remaining focused on cube reorientation and relying on visual pose estimation at deployment. Visual Dexterity extended reorientation to novel geometries and arbitrary target rotations in $\mathrm{SO}(3)$~\cite{chen2023visual}, but its visuomotor policy relies on depth-camera point clouds. From Simple to Complex Skills further addressed symmetric and textureless objects using an object-pose estimator~\cite{qi2025hierarchical}; however, its controller decomposes reorientation into a high-level planner and separately pretrained single-axis policies, with segmented depth input at deployment. In contrast, our method directly achieves goal-conditioned in-hand reorientation about different commanded axes with a single policy, without axis-specific policy pretraining or external vision and tactile sensing.

\noindent\textbf{Privileged Policy Learning and Proprioceptive Adaptation.}
Learning with privileged information uses accurately available simulator states to guide policy optimization while restricting execution to deployable observations. Asymmetric actor--critic and teacher--student schemes have applied this principle to visuomotor control and robust locomotion~\cite{pinto2017asymmetric,chen2020learningcheating,lee2020quadrupedal,miki2022wild}. Rapid Motor Adaptation (RMA) formalized a related formulation in which a base policy is conditioned on a privileged environment latent and an adaptation module predicts that latent online from recent proprioception~\cite{kumar2021rma}. HORA and RotateIt adapted this mechanism to dexterous object rotation, with the latter additionally fusing vision and touch~\cite{qi2023hora,qi2023rotateit}. EcRL and recent joint-sensor distillation likewise show that manipulation-relevant states can be recovered from temporal interaction signals~\cite{rostel2023estimator,yao2026proprioceptive}. Our approach extends this paradigm by reconstructing both object-property and contact latents from proprioceptive history, while further incorporating predictive hand--object motion as temporal cues for adaptation.

\noindent\textbf{World Action Models for Manipulation.}
Predictive world models have long used learned future dynamics to support planning and control~\cite{hafner2019planet,hafner2020dreamer,wu2023daydreamer}. More recently, world action models (WAMs) have coupled future prediction with action generation to learn control-relevant representations for robotic manipulation~\cite{zhen2026actionimages,li2026lightwam,zhu2026dswam,zhao2026fasterwam,zhou2026tau0wm}. DyWA introduced a state-based WAM for generalizable non-prehensile manipulation by jointly predicting robot actions and object states from observation--action history~\cite{lyu2025dywa}. DreamZero extended WAMs to generative video prediction, enabling zero-shot generalization and cross-embodiment transfer~\cite{ye2026dreamzero}. OA-WAM adopted object-centric scene representations to preserve target-object identity under scene changes~\cite{liu2026oawam}. JOPAT jointly predicts visual latents, 2-D point tracks, and actions to improve robustness to occlusion and long-horizon motion~\cite{guan2026jopat}. We extend this paradigm to contact-rich dexterous reorientation by jointly generating manipulation actions and predicting object rotation increments and hand-joint motion.

\section{Method}

\subsection{Task Formulation}The task is formulated as goal-conditioned in-hand object reorientation. The object orientation at time $t$ is represented by a unit quaternion $q_t^{\rm obj}\in\mathbb{S}^{3}$. The commanded rotation is specified by a target rotation axis $\bm{k}\in\mathbb{R}^{3}$ and a target rotation angle $\theta^{\rm goal}$. The corresponding goal orientation $q^{\rm goal}$ is determined by applying the commanded rotation to the initial object orientation $q_0^{\rm obj}$. We define the goal-relative rotation error as $\Delta q_t^{\rm goal}=q^{\rm goal}\otimes(q_t^{\rm obj})^{-1}$, where $\otimes$ denotes quaternion multiplication. The objective is to reorient the object toward the commanded goal orientation while maintaining a stable grasp throughout the manipulation.

\subsection{Pipeline Overview}Our framework builds on the HORA~\cite{qi2023hora} training framework and extends it to goal-conditioned multi-axis reorientation with a 22-DoF, five-finger Sharpa hand. In Stage~1, we train a Proprioceptive World Action Model (PWAM) using privileged object properties and contact information. The PWAM jointly generates manipulation actions and predicts an object rotation increment and hand-joint motion. In Stage~2, the Stage-1 PWAM is frozen, and the ProprioAdapt modules are trained to reconstruct the object-property and contact latents from proprioceptive history augmented with PWAM predictions. During deployment, the accumulated object rotation increment predictions provide object orientation feedback in place of ground-truth orientation, enabling reorientation without privileged object state or direct contact measurements.

\subsection{Stage~1: Proprioceptive World Action Model}
\label{sec:stage1}

\noindent\textbf{PWAM observation. }The observation is defined as
$\bm o_t=\big[\bm a_{t-5:t-1};\mathcal{Q}(\bm q_{t-5:t-1});\Delta q^{\rm goal}_t;\bm{k}\big]$,
where $\bm a_{t-5:t-1}$ denotes the recent action history, $\bm q_{t-5:t-1}$ represents the corresponding robot joint positions, and $\mathcal{Q}(\cdot)$ denotes the normalization operation. The temporal history provides information about recent manipulation dynamics, while the goal-relative rotation error and commanded axis specify the desired reorientation objective.

\noindent\textbf{Privileged representations. }During training, the simulator provides privileged information describing object properties and contact states. The object-property representation contains the recent object position history, object scale, mass, friction coefficient, and center-of-mass offset. An Object Property Encoder maps this information into a compact object-property latent representation $\bm z_t\in\mathbb{R}^{8}$.

The contact state is represented by a short history of binary fingertip-object contact states, where each finger is assigned a binary value indicating whether its fingertip is in contact with the object. A Contact Encoder maps this contact history into a compact contact latent representation $\bm c_t\in\mathbb{R}^{16}$, which captures the grasp interaction state.

\noindent\textbf{Reward and success criterion. }The training reward encourages progress toward the commanded rotation angle about the specified axis while maintaining stable object manipulation. The reward provides positive incentives as the object approaches the commanded rotation and penalizes deviations away from the target. Stable object manipulation is further encouraged by penalizing undesirable behaviors including off-axis rotation, mechanical power consumption, object translation, deviation from the initial hand posture, joint torque, and object drops.

Successful reorientation requires the object to reach the commanded rotation angle about the specified axis with low angular velocity, while the hand joints remain nearly stationary. The task is considered successful when these conditions are satisfied for five consecutive policy steps.

\noindent\textbf{PWAM training and orientation estimation. }The PWAM is defined as $\pi_{\theta}(\bm o_t,\bm z_t,\bm c_t)$, where $\bm o_t$ denotes the deployable observation, and $\bm z_t$ and $\bm c_t$ denote the object-property and contact latents available during Stage-1 training. The PWAM produces the manipulation action $\bm a_t$ together with predictions of the object rotation increment $\Delta\hat{r}_t$ and hand-joint motion $\Delta\hat{\bm q}_t$. The object rotation increment is a relative rotation quaternion defined from the object orientations as $\Delta r_t = q_{t+1}^{\rm obj} \otimes (q_{t}^{\rm obj})^{-1}$, while the joint-motion target is defined as $\Delta\bm q_t = \bm q_{t+1}-\bm q_{t}$. The action output is optimized using Proximal Policy Optimization (PPO)~\cite{schulman2017ppo}, while the predictive outputs are supervised using mean squared error (MSE). The complete Stage-1 objective is

\begin{equation}
\mathcal{L}_{\rm S1}
=
\mathcal{L}_{\rm policy}^{\rm clip}
+
4\mathcal{L}_{V}
-
\beta\mathcal{H}
+
\lambda_{\rm PWAM}\mathcal{L}_{\rm PWAM}.
\label{eq:stage1-loss}
\end{equation}

Here, $\mathcal{L}_{\rm policy}^{\rm clip}$ denotes the PPO clipped surrogate policy loss, $\mathcal{L}_{V}$ denotes the clipped value loss, $\mathcal{H}$ represents the policy entropy, $\lambda_{\rm PWAM}$ controls the contribution of the PWAM predictive objective, and $\mathcal{L}_{\rm PWAM}$ denotes the MSE loss for PWAM predictions.

During deployment, the PWAM-predicted object rotation increments are recursively integrated to estimate the object's orientation. Denoting the unit-quaternion normalization of the predicted object rotation increment by $\mathcal{N}(\Delta\hat{r}_t)$, the estimated orientation is recursively updated from the initial object orientation $q^{\rm obj}_0$ as

\begin{equation}
\hat{q}^{\rm obj}_t=
\mathcal{N}(\Delta\hat{r}_{t-1})
\otimes
\hat{q}^{\rm obj}_{t-1},
\qquad
\hat{q}^{\rm obj}_0=q^{\rm obj}_0.
\label{eq:wam-orientation-rollout}
\end{equation}

In simulation, the initial orientation $q^{\rm obj}_0$ is obtained from the simulator, while in real-world experiments it is initialized as a predefined canonical orientation. The goal-relative rotation error is then computed from the relative rotation between the estimated object orientation $\hat{q}^{\rm obj}_t$ and the goal orientation $q^{\rm goal}$, replacing the unavailable ground-truth object pose when constructing the goal-relative observation.

\begin{table*}[!t]
\centering
\includegraphics*[page=1,width=\textwidth,height=0.15\textheight,keepaspectratio]{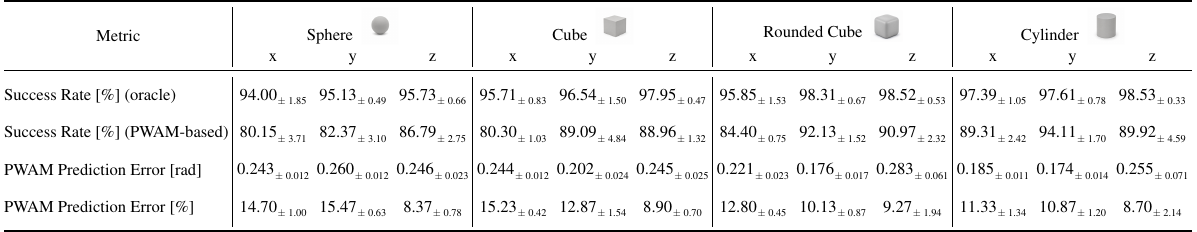}\par
\caption{\textbf{Training-Object Performance. }The proposed method achieves high reorientation success across training-object geometries and rotation axes, while PWAM maintains accurate object orientation estimation with low prediction error.}
\label{tab:training-object-generalization}
\end{table*}

\begin{table*}[!t]
\centering
\includegraphics*[page=2,width=\textwidth,height=0.15\textheight,keepaspectratio]{experiment_table_submission.pdf}\par
\caption{\textbf{Unseen-Object Generalization. }The results demonstrate that the learned policy generalizes effectively to unseen object geometries, maintaining high reorientation success and accurate PWAM-based orientation estimation. }
\label{tab:unseen-object-generalization}
\end{table*}

\subsection{Stage~2: Proprioceptive Adaptation}
\label{sec:stage2}

While PWAM provides predictive motion cues, its action generation still depends on object properties and contact states, which are unavailable during deployment. Stage~2 therefore trains ProprioAdapt modules to infer these task-relevant latent representations from deployable history.

Stage~2 freezes the Stage-1 PWAM, including its action/value components and rotation and joint-motion prediction heads, together with the privileged Object Property Encoder and Contact Encoder. Only the Object Property Adaptation Module and Contact Adaptation Module remain trainable. They respectively output an 8-dimensional object-property latent $\hat{\bm z}_t$ and a 16-dimensional contact latent $\hat{\bm c}_t$.

The history tensor $\bm H_t\in\mathbb{R}^{30\times92}$ contains information from the preceding 30 timesteps. It comprises three streams: joint-state and action history $\{{\bm q}_{t-i}\/, {\bm a}_{t-i}\}_{i=1}^{30}$, PWAM object-rotation-increment predictions $\{\Delta\hat{r}_{t-i}\}_{i=1}^{30}$, and PWAM joint-motion predictions $\{\Delta\hat{\bm q}_{t-i}\}_{i=1}^{30}$ together with their prediction errors $\{\Delta\hat{\bm q}_{t-i}-\Delta\bm q_{t-i}\}_{i=1}^{30}$. Each stream first passes through an MLP channel projection and then a Conv1D temporal encoder. Three learned sigmoid gates weight the resulting features before fusion.

The frozen privileged encoders provide the teacher latents $\bm z_t^{*}$ and $\bm c_t^{*}$. The frozen privileged PWAM produces a reference action $\bm a_t^{*}$ conditioned on the true latents, while the same frozen PWAM, conditioned on the estimated latents, produces the adapted action $\hat{\bm a}_t$. Stage~2 is trained to recover the teacher's privileged representations while preserving the corresponding PWAM behavior. We therefore jointly supervise the adapted latents and the resulting PWAM action, yielding the following objective:
\begin{equation}
\mathcal{L}_{\rm S2}
=
\left\|
\hat{\bm z}_t-\bm z_t^{*}
\right\|_2^2
+
\left\|
\hat{\bm c}_t-\bm c_t^{*}
\right\|_2^2
+
\left\|
\hat{\bm a}_t-\bm a_t^{*}
\right\|_2^2.
\label{eq:stage2-loss}
\end{equation}
\section{Experiments}

We first describe the simulation setup and evaluation metrics in Section~IV-A. Section~IV-B evaluates multi-axis reorientation on both training and unseen object geometries to assess the generalization of the proposed framework. Section~IV-C analyzes, through ablation studies, the contributions of privileged contact information and joint-motion prediction, as well as the effect of incorporating PWAM predictions into the adaptation history. Section~IV-D presents real-world experiments on the Sharpa hand. Finally, Section~IV-E evaluates the reorientation performance of the proposed method on the LEAP Hand to further assess its effectiveness across different hand platforms.

\subsection{Experimental Setup}

\noindent\textbf{Simulation protocol. }All policies are trained and evaluated in Isaac Gym~\cite{makoviychuk2021isaacgym} using the 22-DoF Sharpa hand, unless otherwise specified. The simulator runs at 120~Hz, while the policy is queried at 20~Hz. Episodes begin from stable states drawn from the grasp cache. The training object pool contains three geometric categories: spheres and capsules, cuboids and rounded cuboids, and cylinders. Each category consists of multiple object instances with different shapes and dimensions, providing geometric diversity during training. For the $z$-axis tasks, the training set additionally includes vertically elongated cylinders and cuboids, introducing more challenging object geometries compared with the $x$- and $y$-axis tasks. For each sampled object instance, physical properties including mass, scale, friction, and center-of-mass offset are randomized to improve robustness to variations in object dynamics. During training, target rotation angles are biased toward larger rotations, whereas evaluation angles are sampled uniformly from $[0^\circ,180^\circ]$ for the $x$- and $y$-axis tasks and from $[0^\circ,360^\circ)$ for the $z$-axis tasks.

\noindent\textbf{Evaluation metrics. }We report task success rate and PWAM prediction error. A test episode is considered successful when the rotation error remains below $0.4$~rad for five consecutive steps, while the object angular velocity and joint-angle change also remain within their respective constraints. The rotation error is measured as the difference between the achieved and commanded rotation angles along the specified rotation axis.

To evaluate the accuracy of the PWAM-based orientation estimate, we define the PWAM prediction error as the terminal orientation error between the accumulated PWAM estimate and the simulator ground-truth orientation, measured using the same axis-specific rotation metric. The corresponding percentage error is computed as the absolute PWAM prediction error divided by $\theta^{\rm goal}$; samples with $\theta^{\rm goal}<\pi/4$ are excluded from this percentage-error calculation.

\subsection{In-Hand Reorientation Performance}
Direct comparison with prior in-hand reorientation methods is difficult because most implementations are not publicly available, preventing controlled evaluation on identical hardware and object sets. Moreover, the available open-source methods generally consider different task settings; for example, HORA~\cite{qi2023hora} is designed for single-axis object rotation and thus does not directly match our multi-axis reorientation setting.

The evaluation includes four representative training objects (Sphere, Cube, Rounded Cube, and Cylinder) and four unseen objects (Composite Shape, Polyhedron, Hexagonal Prism, and Egg), with mass, scale, friction, and center-of-mass offset randomized within the same ranges used during training. We consider two object orientation feedback settings. The \emph{oracle} setting replaces the PWAM-based object orientation estimate in the feedback loop with the simulator ground truth, while still using the Stage-2 estimates $\hat{\bm z}_t$ and $\hat{\bm c}_t$. The \emph{PWAM-based} setting uses the full Stage-2 setup, where object orientation is recursively estimated from the accumulated PWAM predictions.

As shown in Tables~\ref{tab:training-object-generalization} and~\ref{tab:unseen-object-generalization}, across all eight objects, the PWAM-based setting achieves average success rates of 84.83\%, 90.39\%, and 90.69\% for rotations about the $x$-, $y$-, and $z$-axes, respectively. The corresponding oracle-to-PWAM performance gaps are 11.20, 6.58, and 7.50 percentage points, while the mean values of PWAM prediction error are 0.217, 0.201, and 0.249~rad, respectively. These results show that the proposed method can achieve stable reorientation about all three rotation axes, while PWAM provides reliable object orientation estimation with low PWAM prediction error and limited performance gaps from the oracle setting.

The full Stage-2 policy achieves an average success rate of 87.38\% across the four training objects, compared with 96.77\% with oracle orientation feedback. On the four unseen objects, the average success rate reaches 89.90\%, while the oracle performance reaches 97.35\%. The mean PWAM prediction error is 0.228~rad on the training objects and 0.217~rad on the unseen objects. The comparable performance on the training and unseen objects demonstrates that the proposed method maintains effective reorientation performance when the object geometry changes.

\begin{figure}[!b]
\centering
\includegraphics[width=\columnwidth,keepaspectratio]{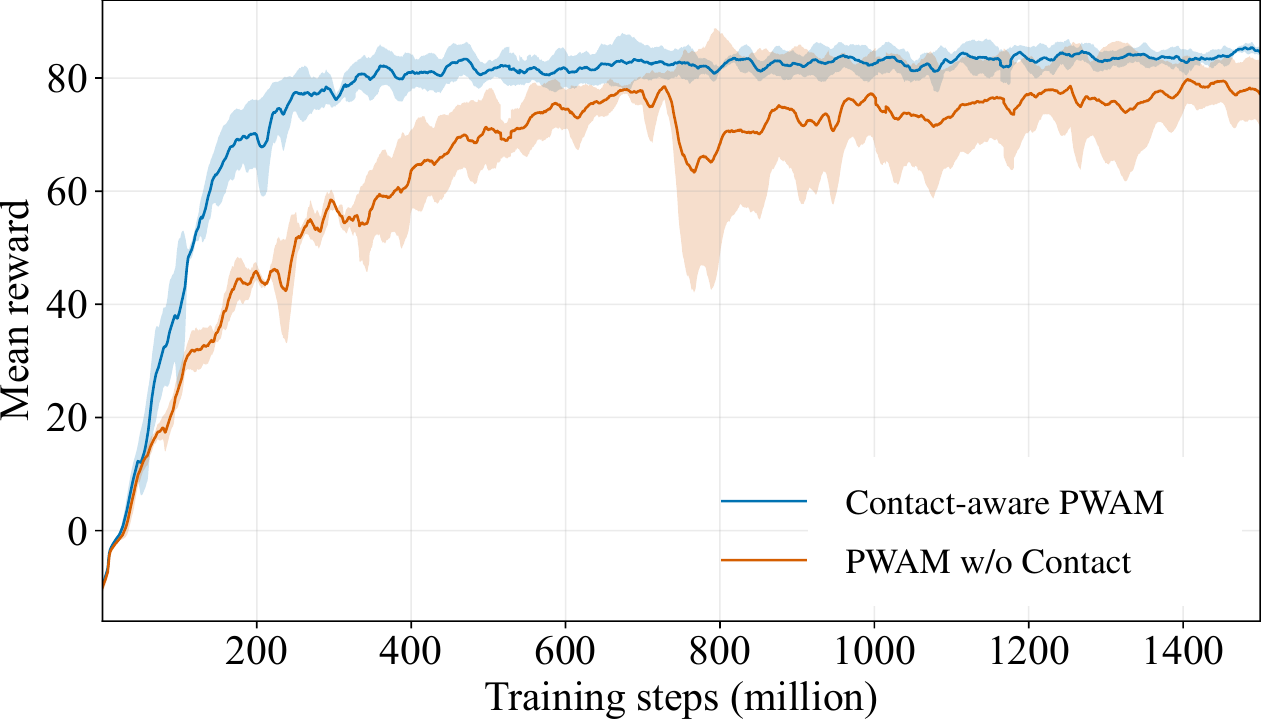}
\caption{\textbf{Contact Information Ablation. }The contact-aware PWAM learns faster, reaches a higher final reward, and exhibits more stable training than the contact-free variant across the training objects and rotation axes.}
\label{fig:contact-ablation}
\end{figure}

\subsection{Ablation Experiments}

\noindent\textbf{Effect of Privileged Contact Information. }We first ablate the privileged contact information during Stage-1 PPO training to evaluate its contribution to PWAM learning. The Contact-aware PWAM receives the binary contact history through the Contact Encoder, whereas the PWAM w/o Contact removes the contact representation entirely.

Fig.~\ref{fig:contact-ablation} reports the episodic reward averaged over all training objects and all commanded rotation axes. The contact-aware PWAM learns substantially faster, reaches a higher asymptotic reward, and exhibits more stable learning with smaller reward fluctuations than the PWAM without contact information. The improvement highlights the value of even low-bandwidth binary contact history for capturing grasp stability during PWAM training.

\noindent\textbf{Effect of Joint-Motion Prediction. }We also investigate the effect of predicting hand-joint motion within PWAM on hand-joint motion quality and downstream reorientation. Table~\ref{tab:dof-metrics} reports the results averaged over all training objects and compares a PWAM variant that predicts only object rotation increments with the complete PWAM, which additionally outputs a prediction of hand-joint motion. Both variants are evaluated without PWAM information in the Stage-2 adaptation history. 

Adding the joint-motion prediction consistently reduces joint acceleration (DoFAcc), torque, and work across all three rotation axes, indicating smoother and more efficient hand-joint motion. The additional prediction also reduces PWAM prediction error and improves downstream reorientation performance, demonstrating the benefit of modeling hand-joint motion within PWAM.

\begin{figure}[!b]

\centering

\includegraphics[width=\columnwidth,keepaspectratio]{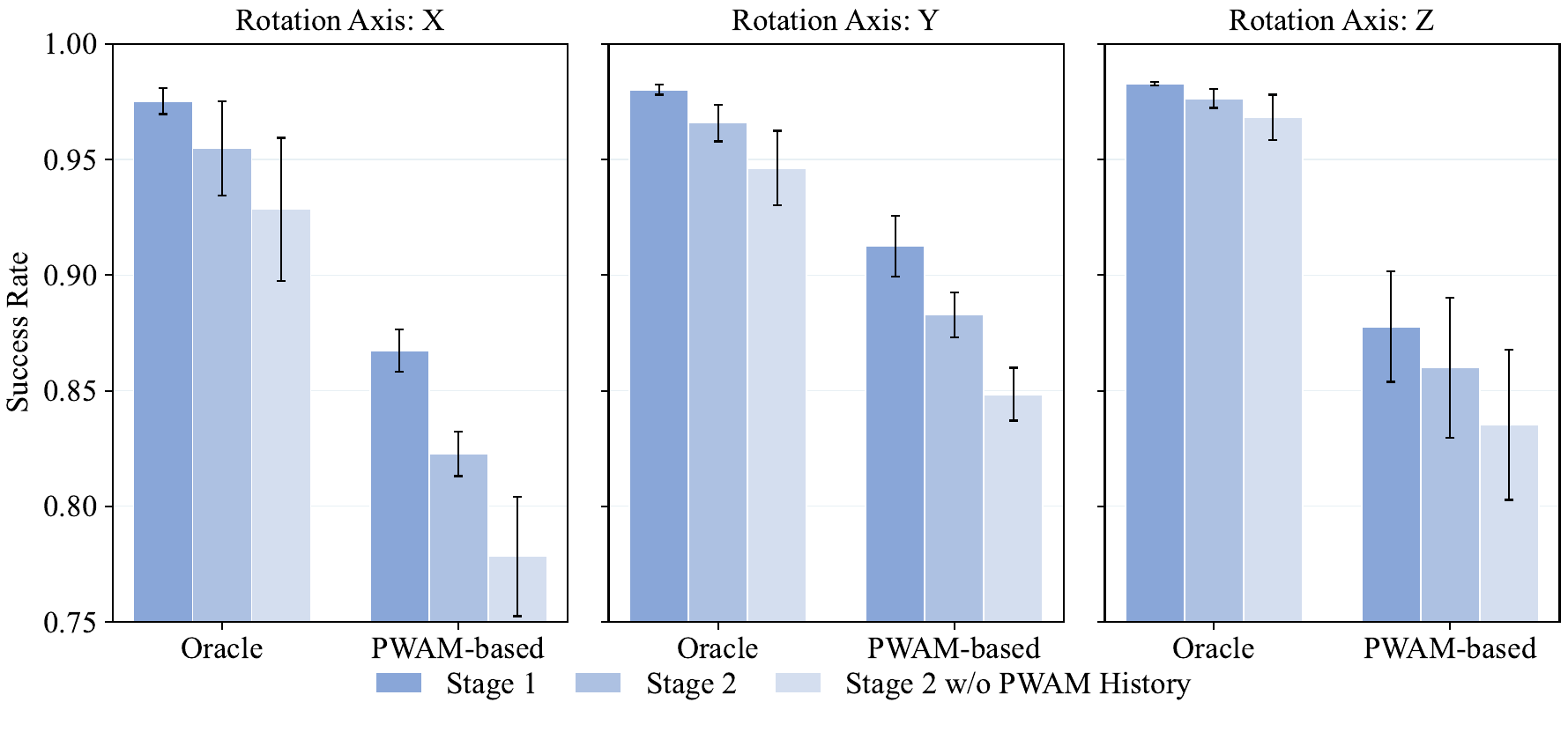}
\caption{\textbf{Ablation of PWAM Information in the Adaptation History. }Incorporating PWAM predictions into the adaptation history consistently improves Stage~2 performance across all three rotation axes and narrows the gap to the privileged Stage~1 policy.}

\label{fig:axis-comparison}

\end{figure}

\noindent\textbf{Effect of PWAM Information in the Adaptation History. }Fig.~\ref{fig:axis-comparison} compares the success rates of Stage~1 PWAM, Stage~2, and Stage~2 without PWAM information in the adaptation history across the three rotation axes, with all results averaged over the entire training object set. Across all axes, Stage~2 consistently outperforms the variant without PWAM history, while remaining below the privileged Stage~1 PWAM. Incorporating PWAM predictions into the adaptation history reduces the Stage~1--Stage~2 performance difference by $4.43$, $3.44$, and $2.47$ percentage points for the $x$-, $y$-, and $z$-axis tasks, respectively. Under oracle orientation feedback, the corresponding reductions are $2.63$, $1.95$, and $0.82$ percentage points. PWAM predictions thus provide additional temporal cues for the adaptation module, enabling more accurate reconstruction of the privileged latent representations and consequently narrowing the performance gap between the privileged Stage~1 PWAM and the history-based Stage~2 policy.

\begin{table}[!t]

\centering
\includegraphics[width=\columnwidth,keepaspectratio]{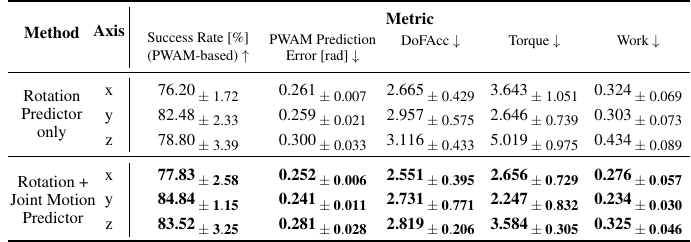}
\caption{\textbf{Joint-Motion Prediction Ablation. }Adding joint-motion prediction consistently improves reorientation success while reducing PWAM prediction error, joint acceleration, torque, and mechanical work across all three rotation axes.}
\label{tab:dof-metrics}

\end{table}

\begin{figure}[!b]

\centering

\includegraphics[width=\columnwidth,keepaspectratio]{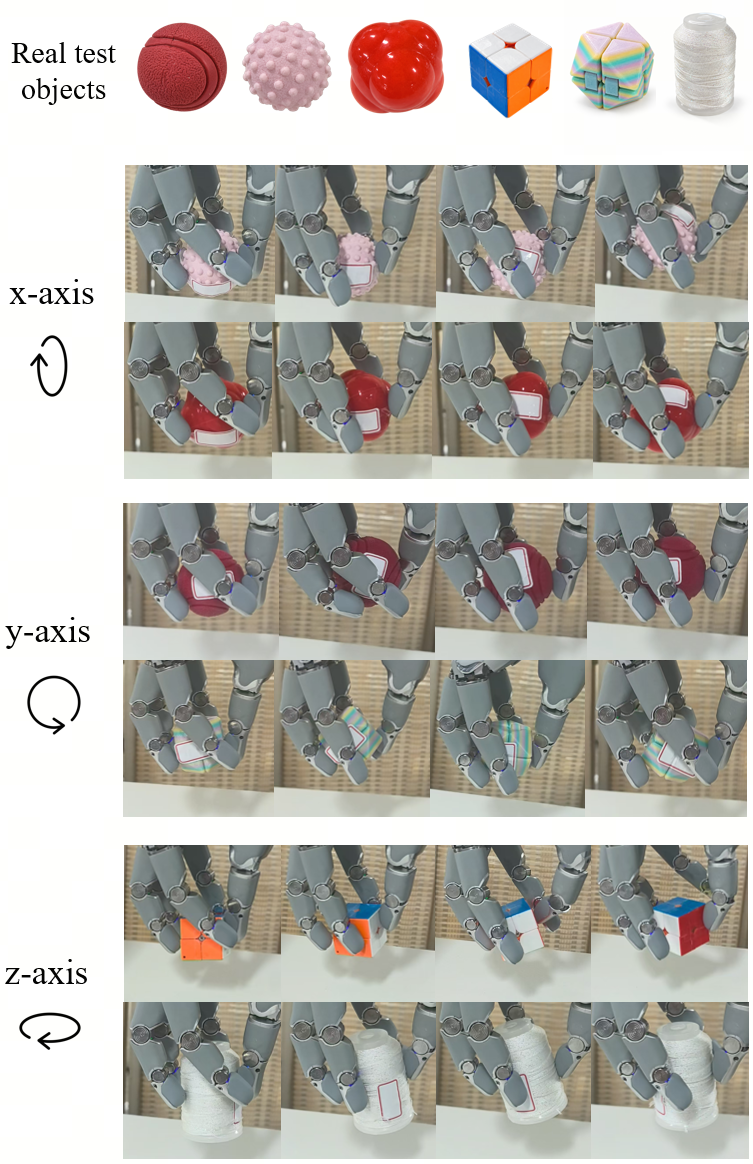}
\caption{\textbf{Real-World In-Hand Reorientation. }The learned policy successfully performs goal-conditioned in-hand reorientation on the real Sharpa hand across different object geometries and commanded rotation axes using only proprioceptive sensing and PWAM-based orientation estimation.}
\label{fig:real-world-experiment}

\end{figure}

\subsection{Real-World Experiments}

We deploy the learned policy on a real 22-DoF, five-finger Sharpa hand for goal-conditioned in-hand reorientation. The experiments are conducted on the six objects shown in Fig.~\ref{fig:real-world-experiment}, covering different object geometries and surface structures. Reorientation is tested about the $x$-, $y$-, and $z$-axes with different commanded target rotation angles. During deployment, the policy relies only on proprioceptive observations and PWAM-based object orientation estimation, without external visual or tactile sensing.

Fig.~\ref{fig:real-world-experiment} shows representative reorientation results for different objects and commanded rotation axes. Across these demonstrations, the hand continuously reorients the objects toward their commanded target orientations, demonstrating effective goal-conditioned in-hand reorientation across different object geometries and rotation axes.

\subsection{Experiments on the LEAP Hand}

To further evaluate the hardware generality of the proposed method, we extend the proposed framework to a LEAP Hand with a different hand morphology and number of actuated joints. We evaluate the policy using the same four training objects and four unseen objects as in Section~IV-B. The reported results are averaged over the four objects in each set and evaluated across the three commanded rotation axes.

As shown in Table~\ref{tab:leap-object-metrics}, the proposed method achieves effective reorientation performance on both the training and unseen object sets. The gap between the PWAM-based and oracle settings is 7.19 percentage points on the training objects and 6.02 percentage points on the unseen objects. The PWAM prediction error remains low across both sets, with mean errors of 0.212~rad and 0.197~rad, respectively, indicating that PWAM can accurately estimate object orientation on a different dexterous hand. These results demonstrate that the proposed approach remains effective across different hardware platforms.

The PWAM-based success rate reaches 89.42\% on the training objects and 91.64\% on the unseen objects, compared with 87.38\% and 89.90\%, respectively, on the Sharpa hand. The slightly higher success rate on the LEAP Hand may be partly attributed to its smaller number of actuated joints, which reduces the complexity of hand-joint motion control and may make the reorientation policy easier to learn.
\begin{table}[!t]

\centering
\includegraphics[width=\columnwidth,keepaspectratio]{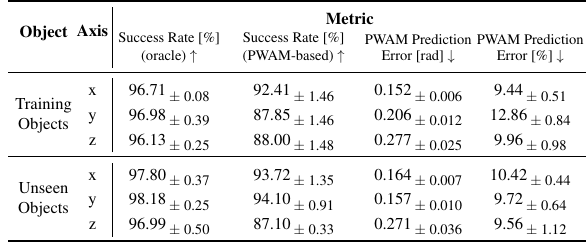}
\caption{\textbf{LEAP Hand In-Hand Reorientation Performance.}
The proposed method maintains effective reorientation performance on the LEAP Hand for both training and unseen objects, with low PWAM prediction error and small gaps between PWAM-based and oracle orientation feedback.}
\label{tab:leap-object-metrics}

\end{table}

\section{Conclusions and Limitations}

In this work, we introduce a Proprioceptive World Action Model (PWAM) for goal-conditioned in-hand object reorientation from proprioceptive sensing. By learning manipulation dynamics and object motion from proprioceptive history, PWAM enables reorientation about multiple commanded axes and generalizes across diverse object geometries. The resulting system further demonstrates effective transfer from simulation to a real dexterous hand without relying on external visual or tactile sensing.

\noindent\textbf{Limitations and Future Work. }Our approach relies on recursively accumulating PWAM-predicted rotations to estimate the object orientation, making long-horizon reorientation susceptible to accumulated estimation drift. Incorporating tactile sensing could provide complementary hand--object interaction information and help correct the estimated object state during manipulation. While PWAM is developed for in-hand object reorientation in this work, the same framework could be extended to other dexterous manipulation tasks that require estimating task-relevant object states from proprioceptive observations. Future work could also extend the reorientation task to more challenging objects, such as long cuboids and objects with complex geometries, to further broaden the applicability of the proposed approach.

\FloatBarrier

\balance

\end{document}